\documentclass[letterpaper, 10 pt, conference]{ieeeconf}  

\IEEEoverridecommandlockouts                              

\title{\LARGE \bf
R2V-LiDARGen: Cross-Embodiment LiDAR Generation from Roadside Infrastructure to Vehicles
}

\author{
    Runyi Huang$^{1,2,3}$,
    Yuheng Shi$^{1,2}$,
    Yichen Zhang$^{1,2,3}$,
    Miao Liu$^{3}$,
    Lei He$^{1,2,*}$,
    Keqiang Li$^{1,2}$%
    \thanks{$^{1}$State Key Laboratory of Intelligent Green Vehicle and Mobility, Tsinghua University, Beijing, 100084, China.}%
    \thanks{$^{2}$School of Vehicle and Mobility, Tsinghua University, Beijing, 100084, China.}%
    \thanks{$^{3}$College of Artificial Intelligence, Tsinghua University, Beijing, 100084, China.}%
    \thanks{$^{*}$Corresponding author:
    \texttt{helei2023@tsinghua.edu.cn}.}%
    \thanks{Project page:
    \url{https://runyih.github.io/r2v_lidargen/}.}%
    \thanks{This work has been submitted to the IEEE for
    possible publication. Copyright may be transferred
    without notice, after which this version may no
    longer be accessible.}%
}

\usepackage{amssymb}
\usepackage{mathtools}
\usepackage{booktabs}
\usepackage{graphicx}
\usepackage{bm}
\usepackage{placeins}
\usepackage[hidelinks]{hyperref}

\begin{document}

\maketitle
\thispagestyle{empty}
\pagestyle{empty}

\begin{abstract}
Large-scale and diverse LiDAR data are crucial for autonomous driving, but collecting vehicle-side LiDAR at scale requires repeated deployment of instrumented vehicles, resulting in substantial acquisition costs. Roadside sensors provide elevated, broad-coverage observations that can be reused to synthesize LiDAR from multiple target-vehicle viewpoints. Existing geometry-based roadside-to-vehicle (R2V) methods, however, are limited to transforming observed measurements and cannot reliably recover weakly observed structures or reproduce the sampling characteristics of real vehicle-mounted LiDAR. To address these limitations, we propose R2V-LiDARGen, a generative framework that converts synchronized roadside observations into vehicle-side LiDAR. 
R2V-LiDARGen combines geometry-aware pseudo-image projection with pseudo-to-camera latent adaptation and leverages a vehicle-domain generative prior to preserve scene correspondence while modeling target-sensor characteristics.
To the best of our knowledge, R2V-LiDARGen is the first generative framework 
specifically designed for roadside-to-vehicle LiDAR generation. 
Experiments on the R2V-Dataset show that R2V-LiDARGen achieves state-of-the-art performance among the evaluated roadside-to-vehicle LiDAR generation methods, with an overall Chamfer Distance (CD) of $1.7035$, reducing CD by $2.56\%$ relative to geometry-based RS2AD-LiDAR and $30.34\%$ relative to an adapted RangeLDM, demonstrating the effectiveness of the proposed method.
\end{abstract}

\begin{figure*}[t]
    \centering
    \includegraphics[width=\textwidth]{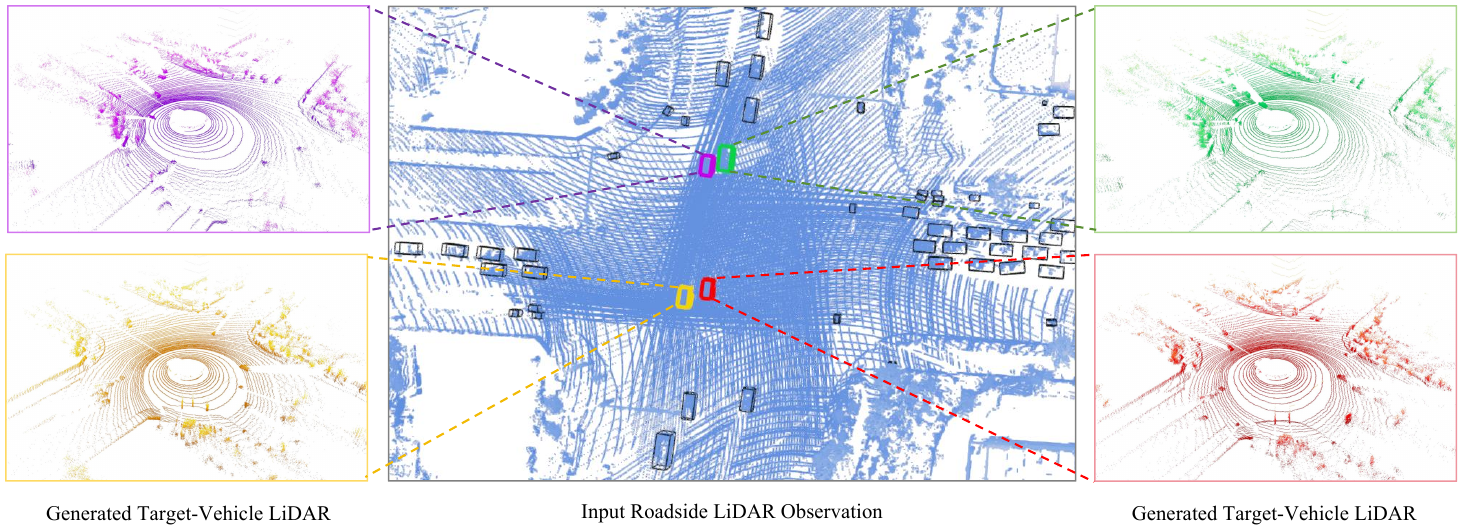}
    \caption{
    \textbf{Illustration of roadside-to-vehicle LiDAR generation.}
    The center panel shows a roadside LiDAR observation of an intersection, with four target vehicles highlighted by colored boxes. The surrounding panels show the corresponding generated target-vehicle LiDAR observations from these four vehicle viewpoints.
    }
    \label{fig:r2v_lidargen_overview}
\end{figure*}

\section{INTRODUCTION}
\label{sec:introduction}
Autonomous driving systems rely on large-scale sensor datasets for training and evaluation~\cite{caesar2020nuscenes,sun2020scalability,chen2024endtoend}.
LiDAR provides precise 3D observations that can directly support end-to-end autonomous driving. 
However, collecting and annotating large-scale vehicle-side LiDAR data is time-consuming and expensive~\cite{liu2023hssda,huang2026rs2ad}. These limitations motivate scalable approaches for synthesizing additional LiDAR data from existing observations.

Existing LiDAR synthesis methods primarily rely on vehicle-centric data. Reconstruction-based approaches~\cite{yang2023unisim,tonderski2024neurad,huang2023nfl,tao2024lidarnerf,wu2024dynfl,zheng2024lidar4d} preserve strong correspondence with the recorded scene, but large viewpoint extrapolation exposes regions that are weakly observed or unobserved along the original vehicle trajectory. Generative approaches instead learn LiDAR data distributions directly, improving realism and diversity~\cite{caccia2019deep,zyrianov2022lidargen,nakashima2024r2dm,hu2024rangeldm}, while conditional variants provide scene-level control by incorporating semantic, visual, or structural cues~\cite{ran2024lidm,xiang2025sgldm,ren2025cosmos}. 
Despite these different synthesis mechanisms, vehicle-centric synthesis remains limited by the local coverage and occlusion of vehicle observations, as a vehicle observes the environment only along its own trajectory and from a local viewpoint.

Recent cross-embodiment sensor conversion instead leverages observations from physically distinct sensing platforms, expanding the available source information while remaining grounded in physically recorded events~\cite{wang2026sensor2sensor,xia2026vrs}.
Roadside sensing is particularly suitable for this setting because fixed LiDAR and cameras can be deployed at elevated positions with broad sensing ranges and 
can continuously observe multiple traffic participants, allowing a single recording to support LiDAR synthesis from multiple target-vehicle viewpoints~\cite{huang2026rs2ad}.
Existing roadside-to-vehicle (R2V) approaches such as RS2AD-LiDAR~\cite{huang2026rs2ad} rely mainly on geometry-based transformation and resampling, limiting their ability to recover sparsely observed structures and reproduce the sampling characteristics of real vehicle-mounted LiDAR.

To address the limitations of geometry-based conversion, we propose R2V-LiDARGen, a generative framework for converting multimodal roadside observations into vehicle-side LiDAR.
To alleviate foreground sparsity under large viewpoint shifts, the framework first aggregates tracked foreground objects across multiple frames and projects the densified roadside geometry into target-vehicle camera views to construct geometry-aware R2V pseudo-images.
For LiDAR generation, we build our framework upon a pretrained LiDAR generative model conditioned on vehicle-side camera images~\cite{ren2025cosmos}, hereafter referred to as the pretrained ImageToLidar model.
We introduce a Pseudo-to-Camera Latent Adapter (P2C-Adapter) to align the latent representation of R2V pseudo-images with the vehicle-side camera latent domain to reduce the representation mismatch while preserving the projected geometry.
To adapt the generative prior to the target sensor, the pretrained ImageToLidar model is fine-tuned on paired vehicle-side camera images and LiDAR scans from our dataset to obtain a vehicle-domain prior that captures the sampling characteristics of the target LiDAR sensor.
The resulting vehicle-domain prior is further fine-tuned with the aligned R2V conditions for roadside-conditioned LiDAR generation.
In this way, R2V-LiDARGen combines scene-grounded roadside geometry with learned vehicle-side generative knowledge rather than relying on direct geometric transformation alone. 
As illustrated in Fig.~\ref{fig:r2v_lidargen_overview}, a single roadside recording can support LiDAR generation from multiple target-vehicle viewpoints.

Experiments on the R2V-Dataset show that R2V-LiDARGen achieves state-of-the-art performance among the evaluated roadside-to-vehicle LiDAR generation methods. It reduces the overall Chamfer Distance (CD) by $2.56\%$ compared with RS2AD-LiDAR and by $30.34\%$ compared with an adapted RangeLDM~\cite{hu2024rangeldm}, while also achieving the lowest Maximum Mean Discrepancy (MMD) and Jensen-Shannon Distance (JSD).

Our main contributions are summarized as follows:
\begin{itemize}
    \item We formulate roadside-to-vehicle LiDAR generation as a cross-embodiment LiDAR conversion task and propose R2V-LiDARGen, which combines geometry-aware roadside conditioning with a learned vehicle-side LiDAR prior to generate LiDAR from multiple target-vehicle viewpoints.
    \item We introduce a P2C-Adapter that aligns roadside-derived condition latents with the vehicle-side camera latent domain, enabling effective adaptation of a pretrained ImageToLidar model under roadside conditioning.
    \item Extensive experiments on the R2V-Dataset demonstrate that R2V-LiDARGen achieves state-of-the-art performance among the evaluated methods, improving both paired geometric fidelity and distributional similarity.
\end{itemize}

\begin{figure*}[t]
    \centering
    \includegraphics[width=\textwidth]{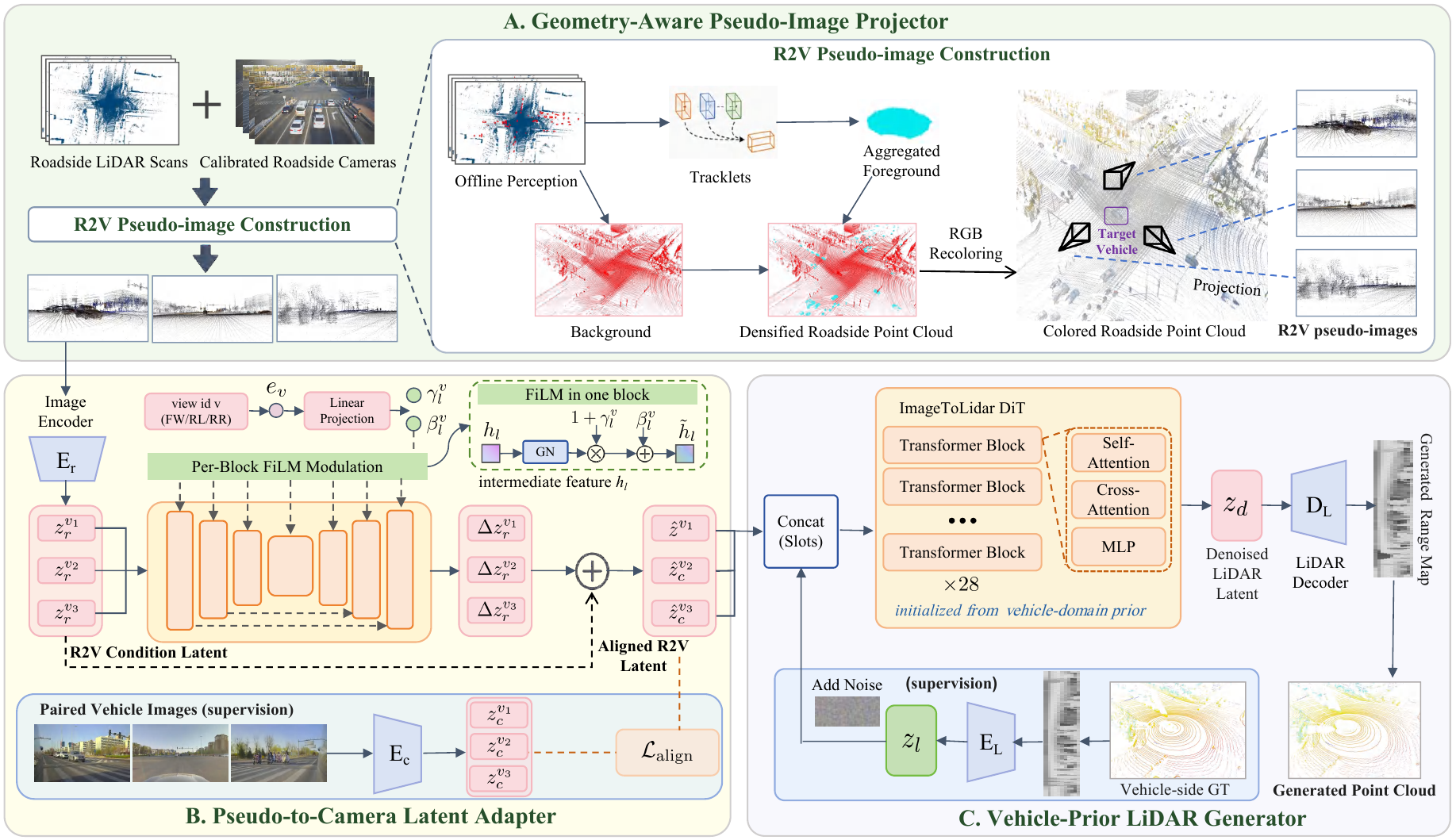}
    \caption{
    \textbf{Overview of R2V-LiDARGen.}
    (A) The Geometry-Aware Pseudo-Image Projector constructs target-view R2V pseudo-images.
    (B) The P2C-Adapter aligns pseudo-image latents with the vehicle-side camera latent domain, using paired vehicle images only during training.
    (C) The Vehicle-Prior LiDAR Generator synthesizes vehicle-side LiDAR from the aligned R2V conditions, where vehicle-side LiDAR is used only for training supervision.
    }
    \label{fig:fig2-framework}
\end{figure*}

\section{RELATED WORK}
\label{sec:related_work}

\subsection{LiDAR Generation from Vehicle-Centric Data}
\label{subsec:vehicle_lidar_synthesis}

Reconstruction-based methods reuse recorded vehicle logs by first recovering a scene representation and then re-simulating LiDAR observations from new sensor poses.
Existing approaches commonly use neural fields~\cite{yang2023unisim,tonderski2024neurad,huang2023nfl,tao2024lidarnerf,wu2024dynfl,zheng2024lidar4d} or Gaussian-based representations~\cite{hess2025splatad,zhou2025lidarrt} to model scene geometry and sensor observations.
These methods preserve strong correspondence with the recorded scene, but large viewpoint extrapolation can expose weakly observed or previously unobserved regions.
Recent work further incorporates diffusion priors to improve extrapolated LiDAR reconstruction~\cite{chen2026lidargspp},  but the achievable viewpoint expansion remains constrained by the underlying reconstruction and extrapolated observations.

Generative methods instead learn LiDAR distributions directly. Unconditional approaches~\cite{caccia2019deep,zyrianov2022lidargen,nakashima2024r2dm,hu2024rangeldm} can synthesize diverse LiDAR scenes from learned priors, but are not grounded in specific recorded traffic events, while conditional methods improve controllability with semantic, visual, or textual cues~\cite{ran2024lidm,xiang2025sgldm,ren2025cosmos}. These methods provide useful LiDAR generative priors, but their conditions may either provide high-level scene guidance without direct sensor evidence of the current traffic event or derive from ego observations without extending sensing coverage.

\subsection{Cross-Embodiment LiDAR Conversion}
\label{subsec:cross_embodiment_conversion}

Cross-embodiment conversion extends the available source observations beyond the ego sensors by transferring sensor information between physically distinct sensing platforms.
Sensor2Sensor~\cite{wang2026sensor2sensor} demonstrates this setting by converting third-party monocular driving videos into an autonomous-vehicle sensor suite containing multi-view images and LiDAR. Since many target-view regions are not observed in the monocular source video, substantial scene content must be inferred during generation.
In the vehicle-to-roadside direction, Xia et al.~\cite{xia2026vrs} combine point-cloud completion and novel-view rendering to generate roadside LiDAR from vehicle-side observations. 
In the reverse direction, RS2AD-LiDAR~\cite{huang2026rs2ad} performs roadside-to-vehicle LiDAR conversion through geometry-based transformation and sensor-specific resampling. It preserves observed roadside geometry but remains limited in recovering weakly observed or missing structures.
R2V-LiDARGen adopts the same source-target setting as RS2AD-LiDAR, but combines roadside-derived geometric conditions with a learned vehicle-side LiDAR prior to model vehicle-side structures and sampling characteristics that are difficult to obtain through direct geometric conversion alone.

\subsection{Condition Adaptation for Pretrained Generative Models}
\label{subsec:adapter_alignment}

Adapting pretrained generative models to new conditioning signals provides an efficient alternative to training large models from scratch. A common strategy is to introduce dedicated conditioning modules while largely preserving the pretrained generative prior.
ControlNet~\cite{zhang2023controlnet} adds trainable branches for spatial control, while T2I-Adapter~\cite{mou2024t2iadapter} introduces lightweight adapters for external structural conditions. Uni-ControlNet~\cite{zhao2023unicontrolnet} further improves the flexibility of conditional adaptation by supporting multiple control signals.
Representation alignment provides a complementary mechanism when the new conditioning signal differs substantially from the representation expected by the pretrained model. For example, SG-LDM~\cite{xiang2025sgldm} aligns semantic conditions with LiDAR representations for semantic-guided synthesis.
Inspired by these approaches, we introduce the P2C-Adapter, which aligns R2V pseudo-image condition latents with the vehicle-side camera latent domain to reduce representation mismatch.

\section{PRELIMINARIES}
\label{sec:preliminaries}

R2V-LiDARGen generates vehicle-side LiDAR from roadside observations in an offline setting. For each segment $s$, let $\mathcal{W}_s$ denote its temporal window and
$\mathcal{O}_s^r=\{\mathcal{P}_{\tau}^{r},\mathcal{I}_{\tau}^{r},\mathcal{B}_{\tau}\}_{\tau\in\mathcal{W}_s}$ denote the corresponding roadside observations, including LiDAR scans, synchronized images, and tracked 3D bounding boxes. Throughout this paper, $\mathbf{T}_{b}^{a}$ denotes the homogeneous rigid transformation from coordinate system $b$ to coordinate system $a$. For a target frame $t\in\mathcal{W}_s$, let $\mathcal{K}_t$ denote the set of target vehicles. Let $f_{\theta}$ denote R2V-LiDARGen parameterized by $\theta$. The roadside-to-vehicle LiDAR generation task is formulated as
\begin{equation}
\left\{
\hat{\mathcal{P}}_{t}^{l_k}
\right\}_{k\in\mathcal{K}_t}
=
\left\{
f_{\theta}
\left(
\mathcal{O}_s^r,
\mathbf{T}_{r}^{l_k}(t)
\right)
\right\}_{k\in\mathcal{K}_t},
\label{eq:r2v_problem}
\end{equation}
where $\hat{\mathcal{P}}_{t}^{l_k}$ denotes the generated LiDAR point cloud for target vehicle $k$ and $\mathbf{T}_{r}^{l_k}(t)$ maps the roadside LiDAR coordinate system $r$ to the LiDAR coordinate system $l_k$ of target vehicle $k$. This formulation enables the same roadside segment to generate LiDAR observations from multiple target-vehicle viewpoints.

R2V-LiDARGen represents vehicle-side LiDAR in a structured range-map space and performs conditional generation in latent space. In a LiDAR range map, rows and columns correspond to the elevation and azimuth sampling patterns of the sensor, respectively, while each valid pixel stores the radial range of the corresponding 3D point. 

For a LiDAR point $(x,y,z)$, its range $r$, azimuth $\phi$, and elevation $\theta$ are defined as
\begin{equation}
    \left\{
    \begin{aligned}
    r &= \sqrt{x^2+y^2+z^2}, \\
    \phi &= \arctan2(y,x), \\
    \theta &= \arcsin(z/r)
    \end{aligned}
    \right.
    \label{eq:range_representation}
\end{equation}

\section{METHOD}
\label{sec:method}

We propose a \textbf{R}oadside-to-\textbf{V}ehicle \textbf{LiDAR} \textbf{Gen}eration framework, termed R2V-LiDARGen. 
The overall pipeline is illustrated in Fig.~\ref{fig:fig2-framework}.
Given roadside observations, the Geometry-Aware Pseudo-Image Projector (Sec.~\ref{sec:geometry_condition}) first constructs target-view R2V pseudo-images with explicit geometric cues, which are then encoded into latent representations.
The Pseudo-to-Camera Latent Adapter (P2C-Adapter, Sec.~\ref{sec:latent_alignment}) subsequently aligns the pseudo-image condition latents with the vehicle-side camera latent domain. 
Finally, the Vehicle-Prior LiDAR Generator (Sec.~\ref{sec:lidar_generation}) synthesizes vehicle-side LiDAR from the aligned R2V conditions using a vehicle-domain prior specialized to the target sensor.
The corresponding optimization objectives are described in Sec.~\ref{sec:training}.

\subsection{Geometry-Aware Pseudo-Image Projector}
\label{sec:geometry_condition}

As illustrated in Fig.~\ref{fig:fig2-framework}A, the Geometry-Aware Pseudo-Image Projector converts roadside LiDAR and calibrated roadside images into structured image-space conditions defined in the target vehicle views. It first consolidates roadside geometry through track-guided foreground densification and then projects it onto the target vehicle-camera planes. The resulting R2V pseudo-images preserve explicit geometric cues about observed scene structures and foreground traffic participants.

\textbf{Foreground Densification.}
Let $s$ denote a data segment, $t$ the target frame, $\tau$ a frame participating in multi-frame aggregation, $m$ the tracking ID of a foreground object, $r$ the roadside LiDAR coordinate system, and $o_m$ the canonical coordinate system of object $m$. For each segment $s$, $\mathcal{W}_s$ contains the frames used for aggregation, and $\prescript{f}{m}{\mathcal{P}}_{\tau}^{r}$ denotes the foreground point cloud of object $m$ at frame $\tau$. Using the tracked 3D bounding-box pose, each observation is transformed into the canonical object frame by $\mathbf{T}_{r}^{o_m}(\tau)$. Observations with the same tracking ID are then accumulated across $\mathcal{W}_s$ and restored to the roadside LiDAR coordinate system at target frame $t$. The resulting densified foreground point cloud $\prescript{f}{m}{\hat{\mathcal{P}}}_{t}^{r}$ is formulated as
\begin{equation}
\prescript{f}{m}{\hat{\mathcal{P}}}_{t}^{r}
=
\mathbf{T}_{o_m}^{r}(t)
\sum_{\tau\in\mathcal{W}_s}
\mathbf{T}_{r}^{o_m}(\tau)
\prescript{f}{m}{\mathcal{P}}_{\tau}^{r}.
\label{eq:foreground_densification}
\end{equation}
Let $\mathcal{M}_t$ denote the set of foreground objects present at frame $t$, and let $\prescript{b}{}{\mathcal{P}}_{t}^{r}$ denote the corresponding background point cloud. Combining the background with all densified foreground objects yields the complete roadside point cloud $\hat{\mathcal{P}}_{t}^{r}$, formulated as
\begin{equation}
\hat{\mathcal{P}}_{t}^{r}
=
\prescript{b}{}{\mathcal{P}}_{t}^{r}
+
\sum_{m\in\mathcal{M}_t}
\prescript{f}{m}{\hat{\mathcal{P}}}_{t}^{r}.
\label{eq:foreground_background_composition}
\end{equation}

\textbf{Vehicle-side Camera-view Projection.}
As shown in the right part of Fig.~\ref{fig:fig2-framework}A, the densified roadside geometry is first associated with appearance information. Let $c_j^r$ denote the coordinate system of the $j$-th roadside camera, where $j\in\{0,1,2,3\}$, and let $\pi_j^r$ denote its calibrated projection function. The point cloud $\hat{\mathcal{P}}_t^r$ is transformed by $\mathbf{T}_{r}^{c_j^r}$ and projected into the four synchronized roadside images. RGB values are assigned by sampling the corresponding image pixels, producing the colorized and densified roadside point cloud $\prescript{c}{}{\hat{\mathcal{P}}}_{t}^{r}$.

For target vehicle $k$, let $l_k$ denote its LiDAR coordinate system, $c_{k,v}$ the coordinate system of camera view $v$, and $\pi_{k,v}$ the corresponding calibrated projection function. The projection of the colorized roadside geometry into target vehicle view $v$ is formulated as
\begin{equation}
\mathcal{U}_{t}^{k,v}
=
\pi_{k,v}
\left(
\mathbf{T}_{l_k}^{c_{k,v}}
\mathbf{T}_{r}^{l_k}(t)
\prescript{c}{}{\hat{\mathcal{P}}}_{t}^{r}
\right).
\label{eq:vehicle_view_projection}
\end{equation}
Here, $v\in\mathcal{V}=\{\mathrm{FW},\mathrm{RL},\mathrm{RR}\}$ indexes the front-wide, rear-left, and rear-right target cameras, respectively. The projected colored points are rasterized using depth ordering, with nearer observations overwriting farther ones. This depth-aware rasterization produces the R2V pseudo-image $R_t^{k,v}$ for each target view $v$.

\subsection{Pseudo-to-Camera Latent Adapter}
\label{sec:latent_alignment}

Although the R2V pseudo-images $R_t^{k,v}$ are geometrically aligned with the target vehicle-camera planes, their appearance and latent distributions remain different from those of real vehicle-side camera observations. Directly using these pseudo-images as conditions therefore introduces a representation-domain mismatch. To bridge this gap while preserving the geometric correspondence established by projection, we introduce the Pseudo-to-Camera Latent Adapter (P2C-Adapter), as illustrated in Fig.~\ref{fig:fig2-framework}B.

For target vehicle $k$, target frame $t$, and view $v$, the pseudo-image encoder $E_r$ maps $R_t^{k,v}$ to the roadside condition latent $z_{r,t}^{k,v}$, while the vehicle-image encoder $E_c$ maps the synchronized vehicle-side camera image $I_t^{k,v}$ to the target latent $z_{c,t}^{k,v}$. The vehicle-side camera branch is used only during training to provide latent supervision for the P2C-Adapter.

As shown in Fig.~\ref{fig:fig2-framework}B, the P2C-Adapter employs a shared multi-scale residual encoder-decoder with view-conditioned feature-wise linear modulation (FiLM)~\cite{perez2018film}. The three camera views share the main transformation parameters, while a learnable view embedding $e_v$ provides view-specific modulation. For residual block $\ell$, a learned linear projection $g_{\ell}$ maps $e_v$ to the view-dependent channel-wise scale $\gamma_{\ell}^{v}$ and shift $\beta_{\ell}^{v}$. Given an intermediate feature $h_{\ell}^{k,v}$, the FiLM-modulated feature $\tilde{h}_{\ell}^{k,v}$ is formulated as
\begin{equation}
\tilde{h}_{\ell}^{k,v}
=
\left(
1+\gamma_{\ell}^{v}
\right)
\odot
\operatorname{GN}
\left(
h_{\ell}^{k,v}
\right)
+
\beta_{\ell}^{v},
\label{eq:film}
\end{equation}
where $\operatorname{GN}(\cdot)$ denotes Group Normalization. This design shares the main latent transformation across views while allowing view-specific modulation of intermediate feature responses.

Rather than predicting a complete target latent from scratch, the P2C-Adapter estimates only the residual correction required for domain alignment. The aligned condition latent $\hat{z}_{c,t}^{k,v}$ is formulated as
\begin{equation}
\hat{z}_{c,t}^{k,v}
=
z_{r,t}^{k,v}
+
\Delta_{\phi}
\left(
z_{r,t}^{k,v};
e_v
\right),
\label{eq:lam}
\end{equation}
where $\Delta_{\phi}$ denotes the view-conditioned residual transformation and the predicted correction is added directly to the roadside condition latent. With the output layer initialized to zero, the P2C-Adapter starts close to an identity mapping and learns only the correction required to map the roadside condition latent into the vehicle-side camera latent domain.

\subsection{Vehicle-Prior LiDAR Generator}
\label{sec:lidar_generation}

As illustrated in Fig.~\ref{fig:fig2-framework}C, the Vehicle-Prior LiDAR Generator performs conditional LiDAR generation from the aligned R2V representations produced by the P2C-Adapter. To incorporate target-sensor generative knowledge, it is initialized from a vehicle-domain prior, obtained by specializing a pretrained ImageToLidar foundation model~\cite{ren2025cosmos} to the target vehicle sensor domain.

The Vehicle-Prior LiDAR Generator organizes one LiDAR latent slot and three aligned condition latent slots into a joint multi-view latent representation. 
The three condition slots remain fixed throughout denoising, while the LiDAR slot is progressively denoised by the Diffusion Transformer (DiT). 

To obtain the latent representation of vehicle-side LiDAR, an autoencoder serves as the LiDAR tokenizer. Its convolutional encoder $E_L$ maps a formatted LiDAR range map to a compact continuous latent, and the decoder $D_L$ reconstructs the range map. 
Given the aligned R2V condition latents $\{\hat{z}_{c,t}^{k,v}\}_{v\in\mathcal{V}}$ produced by the P2C-Adapter, the generated target LiDAR latent $\hat{z}_{t}^{L,k}$ is formulated as
\begin{equation}
\hat{z}_{t}^{L,k}
=
\mathcal{G}_{\psi}
\left(
\left\{
\hat{z}_{c,t}^{k,v}
\right\}_{v\in\mathcal{V}};
\xi
\right)
\label{eq:lidar_generation}
\end{equation}

where $\mathcal{G}_{\psi}$ denotes the DiT-based diffusion sampling process and $\xi\sim\mathcal{N}(\mathbf{0},\mathbf{I})$ denotes the initial Gaussian noise. The generated LiDAR latent is decoded by $D_L$ into a range map and subsequently converted to a physical point cloud.

During training, real target vehicle LiDAR is encoded by $E_L$ to provide the clean LiDAR latent for denoising supervision. 
At inference time, only roadside observations and the target-vehicle transformation are required. The Geometry-Aware Pseudo-Image Projector first constructs the target-view R2V pseudo-images, which are then encoded and aligned by the P2C-Adapter. The resulting condition latents then guide the Vehicle-Prior LiDAR Generator to synthesize the target-vehicle LiDAR.

\subsection{Training Objectives}
\label{sec:training}

To separate target-sensor specialization from cross-embodiment condition transfer, R2V-LiDARGen is optimized with the three training objectives described below.

\textbf{LiDAR Tokenizer.}
To preserve high-fidelity geometric structures during latent compression and reconstruction, the LiDAR tokenizer is fine-tuned on target vehicle LiDAR using a combination of range-map reconstruction, Learned Perceptual Image Patch Similarity (LPIPS), and Gram-matrix feature-correlation losses, following the tokenizer objective of Cosmos-Drive-Dreams~\cite{ren2025cosmos}.

\textbf{P2C-Adapter.}
To make the R2V pseudo-image conditions compatible with the vehicle-domain prior while preserving their projected geometric information, the P2C-Adapter is trained with paired R2V pseudo-image and vehicle-side camera latents, while image encoders are fixed. For each paired sample, the aligned latent $\hat{z}_{c,t}^{k,v}$ is supervised by the corresponding vehicle-side camera latent $z_{c,t}^{k,v}$. The alignment objective is formulated as
\begin{equation}
\mathcal{L}_{\mathrm{align}}
=
\mathcal{L}_{\mathrm{mse}}
+
\lambda_{\mathrm{cos}}\mathcal{L}_{\mathrm{cos}}
+
\lambda_{\mathrm{mom}}\mathcal{L}_{\mathrm{mom}}
+
\lambda_{\Delta}\mathcal{L}_{\Delta}.
\label{eq:alignment_loss}
\end{equation}

Here, $\mathcal{L}_{\mathrm{mse}}$ provides element-wise latent regression, $\mathcal{L}_{\mathrm{cos}}$ encourages angular feature agreement, and $\mathcal{L}_{\mathrm{mom}}$ matches the channel-wise feature statistics~\cite{huang2017adain}. The residual regularizer $\mathcal{L}_{\Delta}=\|\hat{z}_{c,t}^{k,v}-z_{r,t}^{k,v}\|_1$ discourages unnecessary deviation from the source latent. After training, the P2C-Adapter is frozen and provides a fixed latent interface for the final generator fine-tuning.

\textbf{Vehicle-Prior LiDAR Generator.}
The pretrained ImageToLidar foundation model is first fine-tuned using paired vehicle-side camera and vehicle-side LiDAR observations to obtain the vehicle-domain prior. 
To transfer this vehicle-domain prior to roadside-conditioned generation, the resulting DiT is further fine-tuned using a conditional denoising objective. Let $x_{0}^{L,k}$ denote the clean target LiDAR latent, and let $x_{\sigma}^{L,k}$ denote its noisy state at noise level $\sigma$. Following the denoising formulation of the pretrained foundation model~\cite{ren2025cosmos}, the training objective is formulated as
\begin{equation}
\mathcal{L}_{\mathrm{dit}}(c)
=
\mathbb{E}
\left[
w(\sigma)
\left\|
\mathcal{D}_{\psi}
\left(
x_{\sigma}^{L,k},
\sigma,
c
\right)
-
x_{0}^{L,k}
\right\|_2^2
\right],
\label{eq:r2v_diffusion}
\end{equation}
where $\mathcal{D}_{\psi}$ denotes the DiT denoiser, $c$ denotes the condition latents, and $w(\sigma)$ is the noise-dependent weighting. During vehicle-domain prior learning, $c=\{z_{c,t}^{k,v}\}_{v\in\mathcal{V}}$ contains real vehicle-side camera latents. During the final roadside-conditioned fine-tuning, $c=\{\hat{z}_{c,t}^{k,v}\}_{v\in\mathcal{V}}$ contains the aligned R2V condition latents.

\section{EXPERIMENTS}

\begin{figure*}[t]
    \centering
    \includegraphics[width=\textwidth]{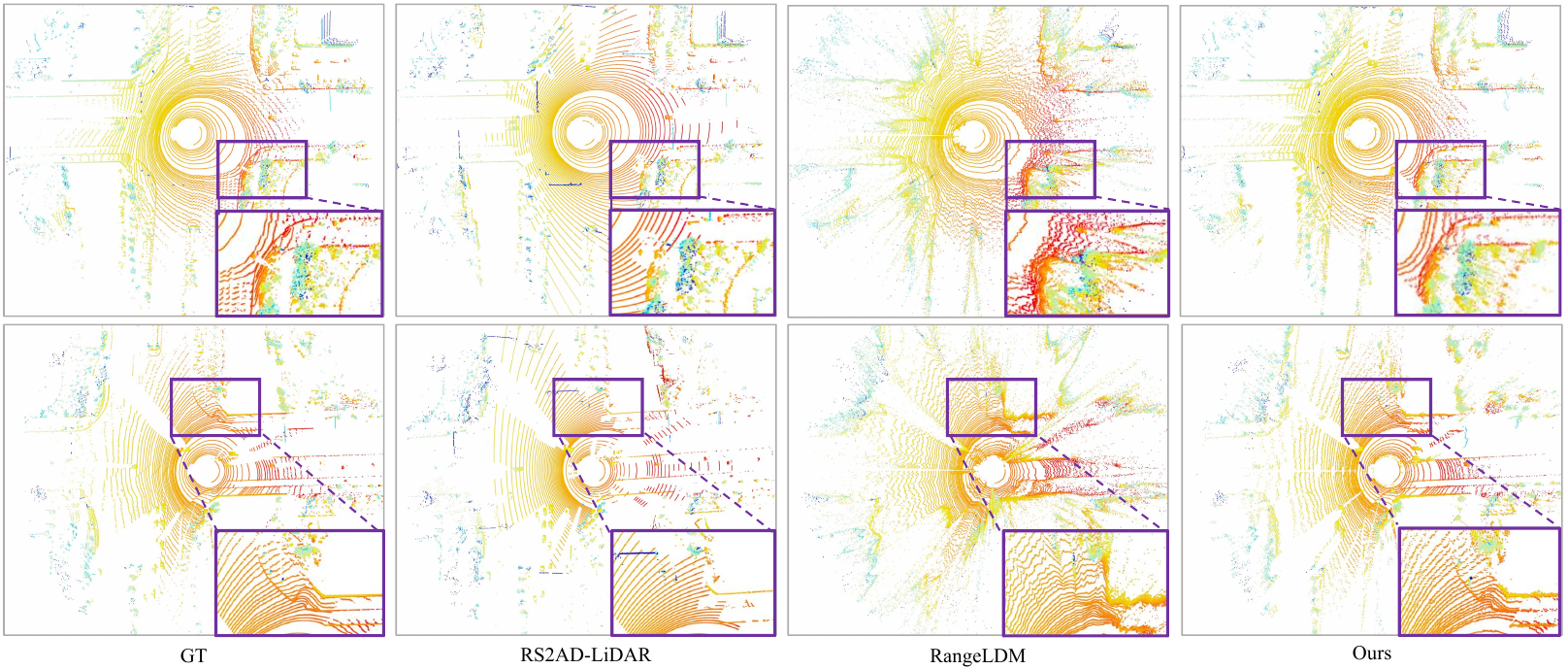}
    \caption{
    \textbf{Qualitative comparison of roadside-to-vehicle LiDAR generation.}
    From left to right, the columns show the vehicle-side LiDAR ground truth and the corresponding results generated by RS2AD-LiDAR, RangeLDM, and R2V-LiDARGen. The purple boxes highlight representative local structures, with enlarged regions shown for detailed comparison.
    }
    \label{fig:qualitative_results}
\end{figure*}

\subsection{Dataset and Experimental Setups}

\textbf{Dataset.}
We conduct all experiments on the R2V-Dataset, a self-collected roadside-vehicle dataset recorded at an urban intersection. The dataset contains 89 synchronized clips with cross-platform calibration, LiDAR and camera measurements, and 3D annotations. The roadside platform consists of four LiDAR sensors and four pinhole cameras. Measurements from the four LiDAR sensors are merged into a unified roadside point cloud. The vehicle platform is equipped with a Pandar64 LiDAR and seven surround-view cameras. Roadside observations are used as source inputs, while synchronized Pandar64 scans serve as the target LiDAR data.

We split the dataset into 60 training clips, 15 validation clips, and 14 test clips. Within each split, we select target-vehicle segments in which the roadside and vehicle sensing regions have high spatial overlap, and each segment contains 20 consecutive frames. This procedure produces 82 training segments, 14 validation segments, and 20 test segments, corresponding to 1640, 280, and 400 frames, respectively. All quantitative results are reported on the held-out 400-frame test set.

\textbf{Evaluation Metrics.}
We evaluate generated LiDAR in both point-cloud and range-map spaces. For paired geometric fidelity, we report Chamfer Distance (CD)~\cite{fan2017pointset} between each generated scan and the corresponding vehicle-side ground truth. Following LiDARGen~\cite{zyrianov2022lidargen}, Maximum Mean Discrepancy (MMD) and Jensen-Shannon Distance (JSD) are used to measure the distributional similarity between generated and real LiDAR. In range-map space, Peak Signal-to-Noise Ratio (PSNR) and Structural Similarity Index Measure (SSIM)~\cite{wang2004ssim} are used to evaluate range reconstruction quality. All point-cloud metrics are evaluated within the $6.5$--$90\,\mathrm{m}$ range.

\textbf{Training Process.}
All experiments are conducted on four NVIDIA A100 80 GB GPUs.
We follow the optimization procedure described in Sec.~\ref{sec:training}.
The learning rates for the P2C-Adapter and the final generator fine-tuning are set to $1.0\times10^{-4}$ and $1.0\times10^{-5}$, respectively.

\subsection{Main Results}

\begin{table}[t]
\centering
\caption{Evaluation of roadside-to-vehicle LiDAR generation. $\downarrow$: lower is better.}
\label{tab:main_comparison}
\small
\setlength{\tabcolsep}{5pt}
\begin{tabular}{lccc}
\toprule
Method
& CD $\downarrow$
& JSD $\downarrow$
& MMD $\downarrow$ \\
\midrule
RS2AD-LiDAR~\cite{huang2026rs2ad}
& 1.7482
& 0.1430
& $3.1400\times10^{-4}$ \\

RangeLDM~\cite{hu2024rangeldm}
& 2.4456
& 0.0627
& $3.0947\times10^{-5}$ \\

R2V-LiDARGen
& $\bm{1.7035}$
& $\bm{0.0546}$
& $\bm{2.4034\times10^{-5}}$ \\
\bottomrule
\end{tabular}
\end{table}

\begin{table*}[t]
\centering
\caption{Evaluation of view-wise CD. FW, RL, and RR denote the conditioning views; FN, FL, FR, and RN denote the remaining Front-Narrow, Front-Left, Front-Right, and Rear-Narrow vehicle views.}
\label{tab:viewwise_cd}
\small
\setlength{\tabcolsep}{6pt}
\begin{tabular}{lccccccc}
\toprule
Method
& CD-FW $\downarrow$
& CD-RL $\downarrow$
& CD-RR $\downarrow$
& CD-FN $\downarrow$
& CD-FL $\downarrow$
& CD-FR $\downarrow$
& CD-RN $\downarrow$ \\
\midrule
RS2AD-LiDAR~\cite{huang2026rs2ad}
& 2.1273
& 1.2357
& 1.6869
& 2.8287
& $\bm{2.0004}$
& $\bm{1.9591}$
& 1.6629 \\

RangeLDM~\cite{hu2024rangeldm}
& 3.2422
& 2.0194
& 2.0937
& 2.8824
& 2.6371
& 3.0197
& 1.9540 \\

R2V-LiDARGen
& $\bm{1.7448}$
& $\bm{1.0199}$
& $\bm{1.0439}$
& $\bm{2.0675}$
& 2.0671
& 2.3795
& $\bm{1.0239}$ \\
\bottomrule
\end{tabular}
\end{table*}

\begin{table*}[t]
\centering
\caption{Ablation study of R2V-LiDARGen. Dense Foreground denotes track-guided foreground densification in the pseudo-image projector. Prior Init. denotes initialization from the vehicle-domain prior. $\downarrow$: lower is better. $\uparrow$: higher is better.}
\label{tab:ablation}
\small
\setlength{\tabcolsep}{5pt}
\begin{tabular}{ccccccccc}
\toprule
ID
& Dense Foreground
& P2C-Adapter
& Prior Init.
& CD $\downarrow$
& PSNR $\uparrow$
& SSIM $\uparrow$
& JSD $\downarrow$
& MMD $\downarrow$ \\
\midrule
1
& 
& \checkmark
& \checkmark
& 1.7935
& 11.3755
& 0.3979
& 0.0591
& $3.3936\times10^{-5}$ \\

2
& \checkmark
& 
& \checkmark
& 2.5489
& 11.1416
& 0.3945
& $\bm{0.0543}$
& $2.4553\times10^{-5}$ \\

3
& \checkmark
& \checkmark
&
& 2.4398
& 11.0381
& 0.3833
& 0.0572
& $2.4952\times10^{-5}$ \\

4
& \checkmark
& \checkmark
& \checkmark
& $\bm{1.7035}$
& $\bm{11.4176}$
& $\bm{0.4004}$
& 0.0546
& $\bm{2.4034\times10^{-5}}$ \\
\bottomrule
\end{tabular}
\end{table*}

For comparison with a learned generative baseline, we adapt RangeLDM~\cite{hu2024rangeldm} to the paired roadside-to-vehicle setting by using the roadside LiDAR range map as the conditioning input and the corresponding vehicle-side LiDAR range map as the generation target. The adapted RangeLDM is trained on the same R2V-Dataset training split as R2V-LiDARGen. This baseline is intended to represent a learned direct cross-view generation strategy, without the explicit target-view geometric projection and pretrained model used by our method.

As reported in Table~\ref{tab:main_comparison}, R2V-LiDARGen achieves the best performance across all three metrics. Its CD of $1.7035$ is $2.56\%$ lower than that of the geometry-based RS2AD-LiDAR and $30.34\%$ lower than that of the adapted RangeLDM. These results demonstrate that R2V-LiDARGen improves both paired geometric fidelity and distributional similarity.

Table~\ref{tab:viewwise_cd} further reports CD across all seven vehicle camera views. R2V-LiDARGen consistently performs best in the FW, RL, and RR conditioning views, and in FN and RN views whose visible regions are covered by the conditioning cameras. 
Performance degrades in FL/FR views, where the available conditioning provides limited direct geometric guidance, indicating that extrapolation beyond the conditioned field of view remains challenging.
Nevertheless, R2V-LiDARGen remains substantially better than the learned generative baseline RangeLDM. The view-wise results therefore show that R2V-LiDARGen benefits strongly from explicit target-view conditioning while retaining meaningful generation capability in partially unobserved regions.

\subsection{Qualitative Results}

The qualitative comparisons in Fig.~\ref{fig:qualitative_results} further demonstrate the advantages of R2V-LiDARGen. RS2AD-LiDAR retains observed geometry but produces incomplete local structures and less realistic scan patterns. 
RangeLDM produces LiDAR patterns that better match the vehicle-side LiDAR distribution, but its generated point clouds contain more scattered noise and show weaker correspondence with the paired target scene. 
In contrast, R2V-LiDARGen produces cleaner point clouds with more complete foreground objects, clearer background structures, and more realistic scan patterns, particularly in the enlarged regions.

\subsection{Ablation Study}

To quantify the contribution of the main designs in R2V-LiDARGen, we conduct controlled ablations on foreground densification, the P2C-Adapter, and initialization from the vehicle-domain prior. Each ablation removes one component from the complete model while keeping the remaining components and evaluation settings unchanged. The quantitative results are summarized in Table~\ref{tab:ablation}.

\textbf{Effectiveness of Foreground Densification.}
Comparing ID 4 with ID 1, removing foreground densification increases CD from $1.7035$ to $1.7935$, corresponding to a $5.28\%$ degradation, and degrades all remaining metrics.
The consistent degradation confirms that multi-frame foreground aggregation provides more informative target-view geometric conditions.

\begin{figure}[t]
    \centering
    \includegraphics[width=\columnwidth]{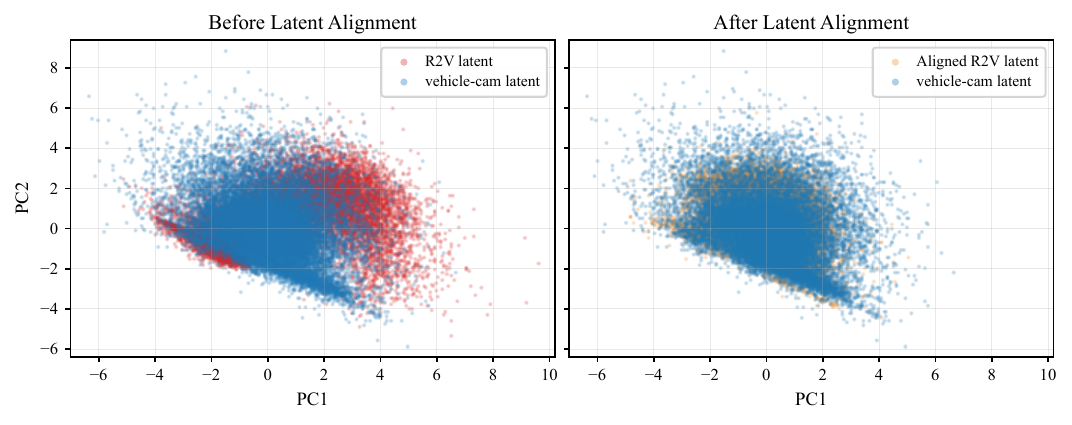}
    \caption{
    \textbf{Latent-space analysis of the P2C-Adapter.}
    PCA visualization of R2V pseudo-image and vehicle-side camera condition latents before and after P2C adaptation. 
    }
    \label{fig:adapter_analysis}
\end{figure}

\textbf{Effectiveness of the P2C-Adapter.}
Comparing ID 4 with ID 2, removing the P2C-Adapter increases CD by $49.63\%$, the largest degradation among all variants. 
Although ID 2 achieves a 0.55\% lower JSD than the complete model, this marginal improvement does not offset the substantial degradation in all other metrics. These results indicate that the P2C-Adapter is critical for preserving scene-specific geometric fidelity while maintaining overall generation quality. The latent-space visualization in Fig.~\ref{fig:adapter_analysis} further shows that the P2C-Adapter reduces the discrepancy between roadside-derived and vehicle-side camera latent distributions.

\textbf{Effectiveness of Vehicle-Domain Prior Initialization.}
Comparing ID 4 with ID 3 isolates the contribution of vehicle-domain prior initialization. Directly initializing the Vehicle-Prior LiDAR Generator from the pretrained ImageToLidar model~\cite{ren2025cosmos}, rather than from the vehicle-domain prior, increases CD by $43.22\%$ and degrades all other metrics, showing the importance of target-sensor specialization.

\subsection{Downstream Detection Task}
\begin{figure}[t]
    \centering
    \includegraphics[width=\columnwidth]{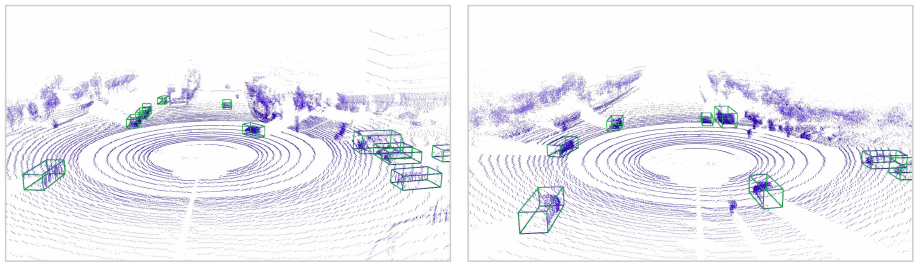}
    \caption{
    \textbf{3D detection on generated LiDAR.}
    A PointPillars detector trained on real vehicle-side LiDAR is directly applied to generated LiDAR from novel target-vehicle viewpoints. Green boxes denote predicted 3D detections.
    }
    \label{fig:downstream_detection}
\end{figure}

To assess the utility of generated LiDAR at novel target-vehicle viewpoints without paired LiDAR ground truth, we directly apply a PointPillars~\cite{lang2019pointpillars} detector trained on real vehicle-side LiDAR from our dataset, without fine-tuning on generated data. As shown in Fig.~\ref{fig:downstream_detection}, traffic participants remain detectable in the generated LiDAR, suggesting that R2V-LiDARGen preserves object-level geometric structures useful for downstream perception.

\section{CONCLUSION}
\label{sec:conclusion}

In this paper, we propose R2V-LiDARGen, a generative framework for roadside-to-vehicle LiDAR generation that reuses roadside observations to synthesize LiDAR measurements from target-vehicle viewpoints. R2V-LiDARGen combines geometry-aware roadside conditioning, latent-domain adaptation, and a vehicle-side LiDAR generative prior to address the large cross-view geometry gap and the representation mismatch between roadside-derived conditions and vehicle-side camera observations. Experiments on the R2V-Dataset demonstrate that R2V-LiDARGen achieves state-of-the-art performance over the evaluated geometry-based and learned generative baselines, validating the effectiveness of the proposed framework and establishing roadside observations as a reusable data source for vehicle-side LiDAR generation.

\textbf{Limitation.}
The current framework relies on three target-view conditioning cameras, whose combined field of view does not span the full $360^\circ$ field around the vehicle.
Consequently, regions outside the observed fields of view receive limited direct geometric and visual guidance, making dynamic traffic participants particularly difficult to recover reliably. Future work will investigate broader multi-view conditioning and more effective generative priors for unobserved regions.







\bibliographystyle{IEEEtran}
\bibliography{references}

\end{document}